\documentclass[sigconf]{acmart}

\setcopyright{none}
\acmConference[Kaggle Competition]{Filament Segmentation Challenge}{2026}{\href{https://www.kaggle.com/competitions/filament-segmentation-2026}{kaggle.com/competitions/filament-segmentation-2026}}
\acmBooktitle{Competition Report}
\acmDOI{}
\acmISBN{}

\usepackage{xcolor}
\newif\ifguideStyle
\guideStyletrue

\usepackage{mathtools}

\usepackage{subcaption}

\usepackage{tabularx}
\usepackage{multirow}

\guideStylefalse

\newcommand{\OOFK}{0.458}
\newcommand{\OOFB}{0.439}
\newcommand{\FOLDK}{0.458 $\pm$ 0.004}
\newcommand{\FOLDB}{0.439 $\pm$ 0.004}
\newcommand{\SQRQK}{0.684 / 0.670}
\newcommand{\SQRQB}{0.678 / 0.648}
\newcommand{\PRK}{0.713 / 0.632}
\newcommand{\PRB}{0.655 / 0.640}
\newcommand{\DIK}{0.672 / 0.523}
\newcommand{\DIB}{0.681 / 0.533}
\newcommand{\FMK}{132 / 149}
\newcommand{\FMB}{234 / 195}
\newcommand{\MNK}{197 / 204}
\newcommand{\MNB}{347 / 261}
\newcommand{\DELTAK}{+0.019}
\newcommand{\DELTAKCI}{[+0.015, +0.023]}
\newcommand{\EXAMPLECAPTION}{Observations at the 25th, 50th and 75th percentile of per-image PQ (one per fold), not hand-picked.}
\newcommand{\ERRORTEXT}{Compared with the baseline, K removes 25\% of the false positives (2,082 vs.\ 2,766) and 44\% of the fragmented filaments (132 vs.\ 234) at the cost of 2\% more misses (3,019 vs.\ 2,949 FN).}
\newcommand{\ABLATIONCNXS}{F01-K: ConvNeXt-Small U-Net as 5th member & $-$0.004 [$-$0.007, $-$0.000] \\ F0-K: 2nd seed of our ConvNeXt-T as 5th member & $-$0.002 [$-$0.007, +0.003] \\}

\begin{document}

\title{Filament-Level Fusion of Whole-Disk U-Nets with a Learned Candidate-Quality Head}
\subtitle{A Solution to the Solar Filament Segmentation Challenge 2026} 

\author{Elian Alfonso L\'opez Preciado}
\affiliation{%
  \institution{Independent}
  \city{Le\'on, Guanajuato}
  \country{Mexico}
}
\email{alfonsolopezelian@gmail.com}

\begin{abstract}
    This report describes our solution to the Solar Filament Segmentation Challenge~2026, a Kaggle competition on automatic segmentation of solar filaments in GONG H-$\alpha$ observations. Our system predicts every test image with twenty whole-disk ConvNeXt-T U-Nets (four model families $\times$ five cross-validation folds, eight-way test-time augmentation), turns every probability map into filament candidates, scores each candidate with a small CNN that predicts its matched IoU, and fuses the candidates of all members at the filament level rather than averaging maps. It reaches a public-leaderboard PQ of 0.39 and an out-of-fold PQ of \OOFK{} on the 707 training observations (\OOFB{} for our single-family baseline). We also report a metric audit, a leave-one-family-out ablation showing that every family contributes, and ten controlled experiments that did \emph{not} improve PQ, including Mask R-CNN members, a larger encoder, topology-aware losses, graph reconnection, a physical contrast prior and image-adaptive thresholds.
\end{abstract}

\maketitle

\section{Introduction}
    This report goes over the details of our submitted solution to the Solar Filament Segmentation Challenge~2026 \cite{filament-segmentation-2026}. The challenge, launched on July~10,~2026, is organized by the Earth-Space AI Research (ESAIR) Lab\footnote{\href{https://www.esairlab.com/home}{www.esairlab.com/}}. This challenge utilizes the MAGFiLO dataset for evaluation of the segmentation algorithms \cite{ahmadzadeh2024dataset}.
    The score is Panoptic Quality (PQ) \cite{kirillov2019panoptic}, computed separately for every annotator of every image and pooled. Our design follows three observations from out-of-fold (OOF) error analysis: (i) most of the PQ loss comes from \emph{missed} and \emph{spurious} filaments, not from fragmentation or merging (for our single-family baseline on fold~0, 3.2\% of ground-truth filaments are fragmented and 2.4\% of predictions merge several filaments); (ii) post-processing a single averaged map saturates quickly; (iii) models trained with different seeds/resolutions make different candidate-level errors. We therefore spend capacity on \emph{candidate selection across models}. Contributions: a leakage-safe validation protocol, a filament-level fusion of our own and public models, a metric audit, and a set of negative results with confidence intervals.

\section{Methodology}\label{sec:methodology}

\begin{figure}[t]
  \centering
  \includegraphics[width=\linewidth]{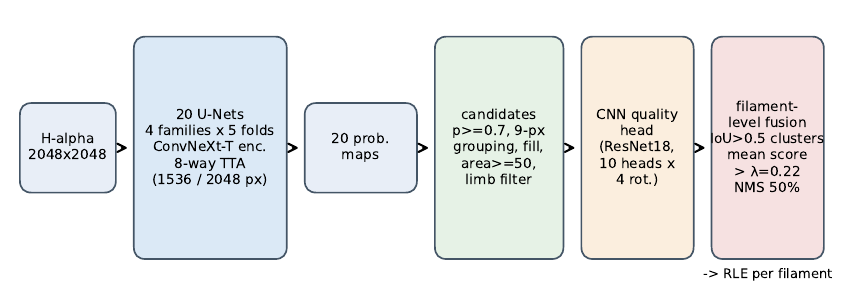}
  \caption{End-to-end inference pipeline. Only the test H-$\alpha$ image is used; no metadata enters the model.}
  \label{fig:pipeline}
\end{figure}

\paragraph{Data and splits.} The training set has 707 observations (2048$\times$2048 JPEG), each annotated by one to three annotators (411/145/151 observations with 1/2/3 annotators; 1,154 annotator-images; 8,199 filaments, median area 1,228\,px, median width $\approx$12\,px). Instances span three orders of magnitude in area and many are only a few pixels wide (Sec.~\ref{sec:evaluation}). All models use five folds defined by \texttt{md5(observation) mod 5}, so all annotators of an observation stay in the same fold; every OOF number below comes from a model that never saw that observation. As a second, stricter check we held out 19 complete calendar months (105 observations) and tuned only on the other 602.

\paragraph{Segmentation network.} Each member is a whole-disk U-Net: a ConvNeXt-Tiny encoder \cite{liu2022convnet} (ImageNet-pretrained) with a five-level decoder (256/128/64/32/16 channels) and two logits (foreground, instance boundary). Training (our family): one randomly chosen annotator per sample, loss BCE + Dice on the foreground plus 0.2$\times$ boundary BCE, rotations/flips and mild photometric augmentation, AdamW, EMA (0.99); 30 epochs at 1024\,px then 24 epochs at 1536\,px on one T4 GPU per fold ($\approx$2\,h). Inference averages logits over the eight dihedral transforms. Three further families (\texttt{g1536a}, \texttt{g1536b} at 1536\,px; \texttt{g2048} fine-tuned at 2048\,px) are public CC0 checkpoints trained with the same MIT code and the same folds \cite{gaur2026nso}.

\paragraph{Candidates.} Unlike the baseline (one averaged map, strict filter: $p\geq0.7$, 17-px grouping, area $\geq$300\,px, mean probability $\geq$0.9), the fusion extracts permissive candidates and lets the learned head decide. A map is thresholded at 0.7; connected components closer than 9\,px are grouped into one instance (dilation, labels multiplied back by the foreground so masks are not thickened); holes are filled; instances under 50\,px or centred outside the disk are dropped.

\paragraph{Candidate-quality head.} A ResNet18 receives a 128$\times$128 crop around each candidate with four channels (H-$\alpha$ image, probability map, candidate mask, other candidates) and the log crop size, and regresses the candidate's matched IoU averaged over annotators (0 if unmatched). It is cross-fitted on five observation groups with two seeds, so OOF candidates are scored only by heads that never saw them; test candidates by the mean of all ten heads and four rotations.

\paragraph{Filament-level fusion.} Candidates of different members that overlap with IoU\,$>$\,0.5 form a cluster whose score is the mean member score (a member without a candidate there contributes 0) and which is represented by its best-scored candidate. Clusters scoring above $\lambda$ are kept best-first unless they overlap an already kept mask by more than half of the smaller one, so the output instances never duplicate each other. $\lambda$=0.22 is the OOF optimum; on test (20 members instead of 4) $\lambda$ is set so the number of filaments per image matches the OOF rate, which again gives 0.22. Fusing at the filament level keeps sharp member masks, whereas averaging maps blurs thin structures.

\begin{figure}[t]
  \centering
  \includegraphics[width=\linewidth]{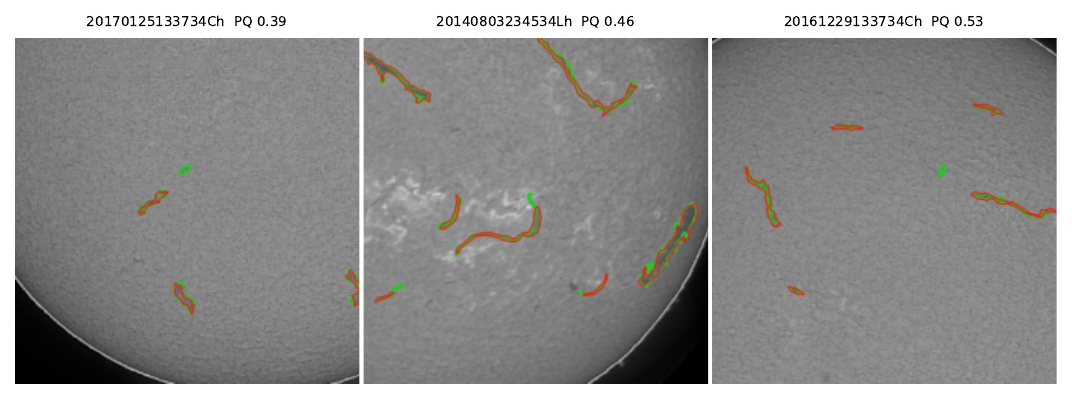}
  \caption{OOF examples (cropped). Green: annotator; red: our filaments (fusion K). \EXAMPLECAPTION}
  \label{fig:examples}
\end{figure}

\section{Evaluation}\label{sec:evaluation}

\paragraph{Protocol.} Our PQ implementation is checked against the organisers' self-evaluation code on 13 synthetic edge cases (empty prediction, split, merge, IoU exactly 0.5, several annotators, duplicates) and on real OOF predictions; both agree to $10^{-6}$. Every tuned quantity (thresholds, $\lambda$, fusion variants) is chosen on OOF data only; comparisons use a paired bootstrap over observations (2,000 resamples) and new components are accepted only if the 95\% interval of $\Delta$PQ excludes zero.

\begin{table}[t]
\caption{OOF results on all 707 training observations (1,154 annotator-images); per-fold mean $\pm$ std. $\lambda$=0.22 is the OOF optimum; choosing $\lambda$ on four folds and scoring the fifth selects 0.22 in four of five folds and gives PQ 0.4575.}
\label{tab:main}
\small
\begin{tabular}{lcc}
\toprule
 & Own family (baseline) & Fusion K (final) \\
\midrule
PQ & \OOFB{} & \OOFK{} \\
PQ per fold & \FOLDB{} & \FOLDK{} \\
SQ / RQ & \SQRQB{} & \SQRQK{} \\
Precision / Recall & \PRB{} & \PRK{} \\
Binary Dice / IoU & \DIB{} & \DIK{} \\
Fragmented GT / merged pred. & \FMB{} & \FMK{} \\
Organisers' 1:n / n:1 relations & \MNB{} & \MNK{} \\
\midrule
Held-out months PQ & 0.4265 & 0.4474 \\
Public leaderboard PQ & 0.38 & 0.39 \\
\bottomrule
\end{tabular}
\end{table}

\paragraph{Main result.} Table~\ref{tab:main}: fusion K improves PQ over our own five-fold family by \DELTAK{} (95\% CI \DELTAKCI{}), on held-out months by +0.021 [+0.011, +0.031], and on the public leaderboard from 0.38 to 0.39. The gain comes from rejecting spurious candidates (fewer FP) while keeping sharp masks. K trades recall for precision: on held-out months it misses more filaments than the baseline (249 vs.\ 213), so it failed the stricter rule we had pre-registered (at most 10\% extra misses) and was kept on PQ alone. The public score is $\approx$0.06 below OOF, a gap also reported by another OOF-validated public U-Net (OOF 0.45, public 0.39); the public split has only $\approx$90 images, so we never tuned on it.

\begin{table}[t]
\caption{Controlled experiments, $\Delta$PQ with 95\% paired-bootstrap CI. Split and reference: HM = held-out months vs.\ baseline; F0 = fold-0 OOF vs.\ the same model family; F0-K / F01-K = fold-0 / fold-0+1 OOF vs.\ fusion K with $\lambda$ cross-fitted on two halves; 5F-K = all 707 OOF observations vs.\ K, five-fold cross-fitting.}
\label{tab:ablation}
\small
\begin{tabular}{p{4.6cm}c}
\toprule
Change & $\Delta$PQ \\
\midrule
HM: no TTA (vs.\ 8-way) & $-$0.019 [$-$0.031, $-$0.008] \\
HM: graph/collinear fragment reconnection & +0.002 [+0.000, +0.007] \\
F0: skeleton-recall loss \cite{kirchhoff2024skeleton} & $-$0.010 [$-$0.021, $-$0.000] \\
F0: 2048-px fine-tune & $-$0.005 [$-$0.015, +0.005] \\
F0: ResNet34 member, 50/50 map blend & +0.001 [$-$0.007, +0.010] \\
F0-K: Mask R-CNN \cite{he2017mask} as 5th fusion member & $-$0.009 [$-$0.016, $-$0.001] \\
F0-K: + confident non-overlapping Mask R-CNN & $-$0.002 [$-$0.005, +0.001] \\
F0-K: dark-contrast physical prior & +0.000 [$-$0.002, +0.003] \\
5F-K: image-adaptive $\lambda$ (707 obs, 5-fold) & $-$0.001 [$-$0.001, $-$0.000] \\
\ABLATIONCNXS
\bottomrule
\end{tabular}
\end{table}

\paragraph{What did not help (Table~\ref{tab:ablation}).} Topology-oriented ideas target an error class that is small here: reconnecting fragments by endpoint distance and tangent agreement fixes few cases, and a skeleton-recall loss recovers thin filaments but adds false positives and merges. Mask R-CNN finds more filaments (fold 0: 1,122 vs.\ 1,052 TP) but with many more false positives (950 vs.\ 521); neither voting it into the fusion nor adding only its confident non-overlapping instances helps. A physics prior (local dark contrast and black-top-hat response of each candidate) is already captured by the quality head. More members of the same kind do not help either: a larger encoder (ConvNeXt-Small, pre-registered gate) and a second seed of our family both lower PQ slightly, so the fusion's gain comes from the diversity of the four existing families, not from their number.

\paragraph{Why the fusion works (Table~\ref{tab:families}).} Removing any one family lowers PQ, and the 2048-px family matters most: it is the only member that sees the full resolution, so it contributes candidates the 1536-px models miss. Each family alone, passed through the same quality-head filter, stays 0.008--0.014 below the full fusion.

\begin{table}[t]
\caption{Leave-one-family-out ablation of fusion K on all 707 OOF observations ($\lambda$ chosen on four folds, applied to the fifth). $\Delta$PQ vs.\ the full fusion with 95\% paired-bootstrap CI.}
\label{tab:families}
\small
\begin{tabular}{lcc}
\toprule
Members & PQ & $\Delta$PQ \\
\midrule
All four families (K) & 0.4583 & -- \\
without \texttt{g1536a} & 0.4573 & $-$0.001 [$-$0.002, +0.000] \\
without \texttt{g1536b} & 0.4561 & $-$0.002 [$-$0.004, $-$0.001] \\
without \texttt{g2048} & 0.4548 & $-$0.004 [$-$0.006, $-$0.002] \\
without our family & 0.4569 & $-$0.002 [$-$0.003, +0.000] \\
best single family (\texttt{g1536a}) & 0.4504 & $-$0.008 [$-$0.011, $-$0.005] \\
\bottomrule
\end{tabular}
\end{table}

\begin{figure}[t]
  \centering
  \includegraphics[width=0.49\linewidth]{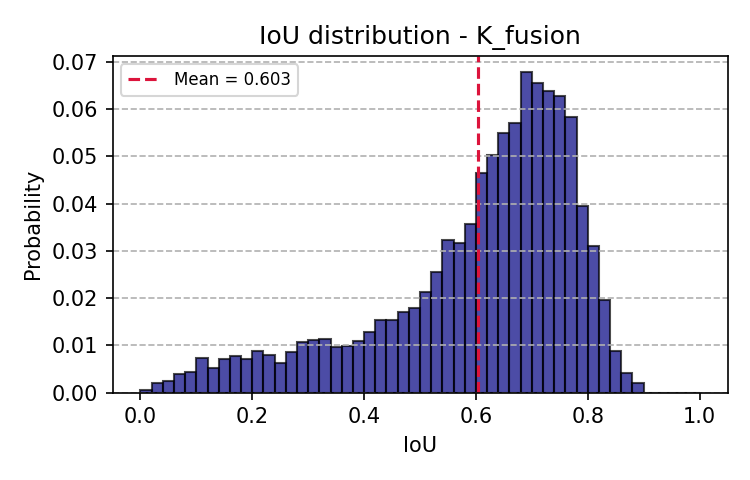}\hfill
  \includegraphics[width=0.49\linewidth]{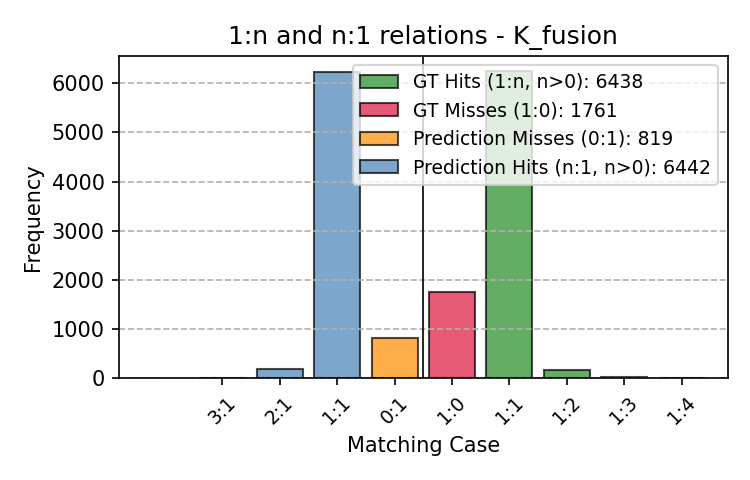}
  \caption{Organisers' self-evaluation plots on OOF predictions of fusion K: IoU distribution of overlapping pairs (left) and one-to-many / many-to-one relations (right).}
  \label{fig:dist}
\end{figure}

\paragraph{Error analysis and limits.} \ERRORTEXT{} Annotators disagree strongly: scoring one annotator against another on the 296 multi-annotator observations gives a mean PQ of only 0.34 (598 pairs, interquartile range 0.23--0.45), lower than what the model reaches against each annotator, because the model learns a consensus shape. Most remaining misses are thin filaments (recall 0.51 for width $<$\,6\,px vs.\ 0.67 for $\geq$\,13\,px) and about half of them were drawn by a single annotator, so recovering them also creates false positives for the other annotators.

\paragraph{Metric audit.} The scorer counts every prediction with IoU\,$>$\,0.5 as a true positive, so a duplicated correct mask is counted twice and raises PQ. We reproduced this in a unit test and did \emph{not} use it: our fusion forbids overlapping outputs.

\paragraph{Cost.} Maps: $\approx$1.5\,s per image per model on a T4 GPU (8-way TTA), i.e.\ $\approx$30\,s per image for 20 models; scoring the candidates of 20 members with the heads and fusing took 9{,}714\,s for the 180 test images on an 8-core laptop CPU (54\,s per image; much faster on GPU). Re-running this step from the stored maps reproduces our submitted file byte for byte; running \texttt{pipeline.ipynb} from the weights on a T4 (1.8\,h) reproduces it at PQ 0.998 against the submitted file (GPU non-determinism moves a few borderline candidates). All weights (1.65\,GB) and code are in the repository; \texttt{pipeline.ipynb} regenerates the submission without retraining.

\paragraph{Strengths, weaknesses, next steps.} Strengths: honest validation, sharp instance masks, no overlapping outputs, reproducible end to end. Weaknesses: thin and faint filaments, compute (20 models), $\lambda$ transfer by rate matching. Next steps: annotator-aware targets (predict the probability that a majority of annotators draw a filament), larger encoders trained longer, and distillation of the ensemble into one model.

\section{Acknowledgment}\label{sec:acknowledgment}
    The organization of the Filament Segmentation Challenge 2026 is partially supported by the U.S. National Science Foundation (NSF) under Grant No. 2209912 and 2433781, directorate for Computer and Information Science and Engineering (CSE), and Office of Advanced Cyberinfrastructure (OAC), and Grant No. 2511630, AST Division Of Astronomical Sciences and MPS Directorate for Mathematical and Physical Sciences.

    The Filament Segmentation Challenge 2026 is sponsored by the U.S. National Science Foundation (NSF) National Solar Observatory (NSO).

    This work utilizes GONG data obtained by the NSO Integrated Synoptic Program, managed by the National Solar Observatory, which is operated by the Association of Universities for Research in Astronomy (AURA), Inc. under a cooperative agreement with the National Science Foundation and with contribution from the National Oceanic and Atmospheric Administration. The GONG network of instruments is hosted by the Big Bear Solar Observatory, High Altitude Observatory, Learmonth Solar Observatory, Udaipur Solar Observatory, Instituto de Astrofísica de Canarias, and Cerro Tololo Interamerican Observatory.

    We thank Pragyaan Gaur for releasing the MIT-licensed code and CC0 weights used by three of our four model families.

    AI coding assistants were used to help develop the implementation code, and machine-translation tools (Google Translate, Gemini) assisted with the English wording. The analysis, results, and text of this report are the author's own.

\bibliographystyle{ACM-Reference-Format}
\bibliography{main}

\end{document}